\documentclass[a4paper, 10pt, conference]{ieeeconf}
\usepackage{FG2027}

\FGfinalcopy 

\IEEEoverridecommandlockouts
\usepackage{graphicx}
\usepackage{times}
\usepackage{amsmath}
\usepackage{amssymb}
\usepackage{booktabs}
\usepackage{multirow}
\usepackage{xcolor}
\usepackage{tikz}
\usetikzlibrary{arrows.meta,positioning}
\usepackage[hyphens]{url}

\newcommand{\N}[1]{\csname num@#1\endcsname}
\expandafter\def\csname num@n.total\endcsname{7{,}921}
\expandafter\def\csname num@n.asd\endcsname{3{,}976}
\expandafter\def\csname num@n.td\endcsname{3{,}945}
\expandafter\def\csname num@fz.td.nq\endcsname{9}
\expandafter\def\csname num@fz.td.png\endcsname{5}
\expandafter\def\csname num@det.miss\endcsname{2}
\expandafter\def\csname num@fz.td.utk\endcsname{407}
\expandafter\def\csname num@fz.td.web\endcsname{120}
\expandafter\def\csname num@src.bulk\endcsname{3{,}418}
\expandafter\def\csname num@src.utk\endcsname{407}
\expandafter\def\csname num@src.web\endcsname{120}
\expandafter\def\csname num@det.rate\endcsname{100.0}
\expandafter\def\csname num@id.ncross\endcsname{15.7}
\expandafter\def\csname num@id.crossmax\endcsname{0.48}
\expandafter\def\csname num@id.fmr040\endcsname{$7.3{\times}10^{-6}$}
\expandafter\def\csname num@id.asd.n\endcsname{80}
\expandafter\def\csname num@id.td.n\endcsname{1{,}843}
\expandafter\def\csname num@id.asd.top10\endcsname{73}
\expandafter\def\csname num@id.asd.max\endcsname{780}
\expandafter\def\csname num@id.asd.maxpct\endcsname{19.6}
\expandafter\def\csname num@id.asd.eff\endcsname{11.9}
\expandafter\def\csname num@id.td.eff\endcsname{551}
\expandafter\def\csname num@id.asd.lo\endcsname{43}
\expandafter\def\csname num@id.asd.hi\endcsname{282}
\expandafter\def\csname num@id.td.lo\endcsname{1{,}328}
\expandafter\def\csname num@id.td.hi\endcsname{2{,}449}
\expandafter\def\csname num@id.asd.multi\endcsname{99.3}
\expandafter\def\csname num@id.td.multi\endcsname{67.2}
\expandafter\def\csname num@id.asd.efflo\endcsname{2.1}
\expandafter\def\csname num@id.asd.effhi\endcsname{20.4}
\expandafter\def\csname num@id.td.max\endcsname{43}
\expandafter\def\csname num@id.td.top10\endcsname{7.4}
\expandafter\def\csname num@id.asd.half\endcsname{4}
\expandafter\def\csname num@id.asd.single\endcsname{26}
\expandafter\def\csname num@leak.asd\endcsname{99.3}
\expandafter\def\csname num@leak.td\endcsname{64.3}
\expandafter\def\csname num@leak.all\endcsname{81.9}
\expandafter\def\csname num@leak.nd.asd\endcsname{56.6}
\expandafter\def\csname num@leak.nd.td\endcsname{3.5}
\expandafter\def\csname num@leak.ex.asd\endcsname{0.1}
\expandafter\def\csname num@leak.ex.td\endcsname{0.3}
\expandafter\def\csname num@leak.asd.lo\endcsname{94.4}
\expandafter\def\csname num@leak.asd.hi\endcsname{99.8}
\expandafter\def\csname num@leak.td.lo\endcsname{46.5}
\expandafter\def\csname num@leak.td.hi\endcsname{80.6}
\expandafter\def\csname num@p.random.best\endcsname{99.9}
\expandafter\def\csname num@p.random.min\endcsname{98.9}
\expandafter\def\csname num@p.identity.best\endcsname{98.6}
\expandafter\def\csname num@p.identity.min\endcsname{91.8}
\expandafter\def\csname num@p.drop.max\endcsname{7.6}
\expandafter\def\csname num@p.drop.min\endcsname{1.3}
\expandafter\def\csname num@p.identity.aucmin\endcsname{0.98}
\expandafter\def\csname num@p.identity.aucmax\endcsname{1.000}
\expandafter\def\csname num@p.identity.sensmin\endcsname{84.4}
\expandafter\def\csname num@p.identity.sensmax\endcsname{97.5}
\expandafter\def\csname num@p.identity.specmin\endcsname{98.7}
\expandafter\def\csname num@p.id1.aucmin\endcsname{0.992}
\expandafter\def\csname num@p.id1.aucmax\endcsname{0.999}
\expandafter\def\csname num@p.id1.nasd\endcsname{80}
\expandafter\def\csname num@p.id1.ntd\endcsname{1{,}843}
\expandafter\def\csname num@p.macro.min\endcsname{93.9}
\expandafter\def\csname num@p.macro.max\endcsname{98.6}
\expandafter\def\csname num@p.id1.sensmin\endcsname{67.9}
\expandafter\def\csname num@p.id1.sensmax\endcsname{88.3}
\expandafter\def\csname num@p.exact.maxdiff\endcsname{0.01}
\expandafter\def\csname num@p.nd.maxdiff\endcsname{0.15}
\expandafter\def\csname num@p.err.ratio.min\endcsname{6}
\expandafter\def\csname num@p.err.ratio.max\endcsname{14}
\expandafter\def\csname num@p.ci.ratio.min\endcsname{4}
\expandafter\def\csname num@p.ci.ratio.max\endcsname{10}
\expandafter\def\csname num@p.arc.random\endcsname{99.1}
\expandafter\def\csname num@p.arc.identity\endcsname{84.6}
\expandafter\def\csname num@p.arc.sens\endcsname{70.5}
\expandafter\def\csname num@nn.rn50.random\endcsname{98.6}
\expandafter\def\csname num@nn.rn50.identity\endcsname{87.7}
\expandafter\def\csname num@nn.eff.random\endcsname{98.5}
\expandafter\def\csname num@nn.eff.identity\endcsname{80.6}
\expandafter\def\csname num@su.ratio.min\endcsname{6}
\expandafter\def\csname num@su.ratio.max\endcsname{14}
\expandafter\def\csname num@su.seen.max\endcsname{0.17}
\expandafter\def\csname num@su.unseen.min\endcsname{0.6}
\expandafter\def\csname num@su.unseen.max\endcsname{2.1}
\expandafter\def\csname num@ps.acc.min\endcsname{92.2}
\expandafter\def\csname num@ps.acc.max\endcsname{99.3}
\expandafter\def\csname num@ps.eff.min\endcsname{92.6}
\expandafter\def\csname num@ps.eff.max\endcsname{97.3}
\expandafter\def\csname num@ps.eff.macro\endcsname{93.8}
\expandafter\def\csname num@ps.rn50.min\endcsname{92.2}
\expandafter\def\csname num@ps.rn50.max\endcsname{96.2}
\expandafter\def\csname num@ps.rn50.macro\endcsname{94.8}
\expandafter\def\csname num@ps.dino.min\endcsname{97.1}
\expandafter\def\csname num@ps.dino.max\endcsname{99.3}
\expandafter\def\csname num@ps.dino.macro\endcsname{98.7}
\expandafter\def\csname num@pt.coarse.acc\endcsname{92.6}
\expandafter\def\csname num@pt.coarse.n\endcsname{43}
\expandafter\def\csname num@pt.prim.acc\endcsname{95.2}
\expandafter\def\csname num@pt.prim.n\endcsname{80}
\expandafter\def\csname num@pt.fine.acc\endcsname{97.3}
\expandafter\def\csname num@pt.fine.n\endcsname{170}
\expandafter\def\csname num@rl.asd.random\endcsname{97.9}
\expandafter\def\csname num@rl.asd.random.max\endcsname{98.9}
\expandafter\def\csname num@rl.asd.id.min\endcsname{50.5}
\expandafter\def\csname num@rl.asd.id.max\endcsname{54.7}
\expandafter\def\csname num@rl.td.random.min\endcsname{53.6}
\expandafter\def\csname num@rl.td.random.max\endcsname{63.7}
\expandafter\def\csname num@pi.n\endcsname{165}
\expandafter\def\csname num@pi.rn50\endcsname{29}
\expandafter\def\csname num@pi.eff\endcsname{51}
\expandafter\def\csname num@pi.dino\endcsname{99}
\expandafter\def\csname num@pr.fsize.identity\endcsname{84.5}
\expandafter\def\csname num@pr.fsize.random\endcsname{85.2}
\expandafter\def\csname num@pr.fsize.auc\endcsname{0.90}
\expandafter\def\csname num@pr.th8.random\endcsname{98.0}
\expandafter\def\csname num@pr.th8.identity\endcsname{70.1}
\expandafter\def\csname num@pr.hist.random\endcsname{97.2}
\expandafter\def\csname num@pr.hist.identity\endcsname{69.4}
\expandafter\def\csname num@pr.all.random\endcsname{97.7}
\expandafter\def\csname num@pr.all.identity\endcsname{81.3}
\expandafter\def\csname num@pr.all.auc\endcsname{0.963}
\expandafter\def\csname num@pr.sharp.identity\endcsname{76.1}
\expandafter\def\csname num@pr.th4.random\endcsname{97.0}
\expandafter\def\csname num@pr.expr.identity\endcsname{67.2}
\expandafter\def\csname num@pr.frame.identity\endcsname{77.1}
\expandafter\def\csname num@pr.qual.identity\endcsname{80.9}
\expandafter\def\csname num@u.sharp.ratio\endcsname{6.8}
\expandafter\def\csname num@u.sharp.d\endcsname{0.92}
\expandafter\def\csname num@u.happy.asd\endcsname{0.35}
\expandafter\def\csname num@u.happy.td\endcsname{0.64}
\expandafter\def\csname num@u.area.asd\endcsname{0.62}
\expandafter\def\csname num@u.area.td\endcsname{0.75}
\expandafter\def\csname num@u.sharp.auc\endcsname{0.83}
\expandafter\def\csname num@age.mae\endcsname{21}
\expandafter\def\csname num@n.attr\endcsname{26}
\expandafter\def\csname num@src.utk.auc\endcsname{0.99}
\expandafter\def\csname num@src.utk.bacc\endcsname{92--96}
\expandafter\def\csname num@src.chance.auc\endcsname{0.49--0.50}
\expandafter\def\csname num@src.lso.fpr.max\endcsname{23.1}
\expandafter\def\csname num@src.lso.fpr.min\endcsname{7.2}
\expandafter\def\csname num@src.lso.spec.min\endcsname{76.9}
\expandafter\def\csname num@src.lso.utk.min\endcsname{91.9}
\expandafter\def\csname num@src.lso.utk.max\endcsname{97.5}
\expandafter\def\csname num@ov.n\endcsname{807}
\expandafter\def\csname num@ov.pct\endcsname{10.2}
\expandafter\def\csname num@ov.auc.min\endcsname{0.980}
\expandafter\def\csname num@ov.auc.max\endcsname{0.997}
\expandafter\def\csname num@ov.prop.auc\endcsname{0.961}
\expandafter\def\csname num@ov.nasdid\endcsname{31}
\expandafter\def\csname num@lad.ctx.racc\endcsname{98.4--98.7}
\expandafter\def\csname num@lad.ctx.acc\endcsname{90.2--93.2}
\expandafter\def\csname num@lad.ctx.auc\endcsname{0.99}
\expandafter\def\csname num@lad.face.racc\endcsname{99.3--99.5}
\expandafter\def\csname num@lad.face.acc\endcsname{92.9--94.5}
\expandafter\def\csname num@lad.face.auc\endcsname{0.99--1.00}
\expandafter\def\csname num@lad.mask.racc\endcsname{78.3--79.5}
\expandafter\def\csname num@lad.mask.acc\endcsname{74.3--76.2}
\expandafter\def\csname num@lad.mask.auc\endcsname{0.80--0.83}
\expandafter\def\csname num@lad.harm.racc\endcsname{91.5--94.2}
\expandafter\def\csname num@lad.harm.acc\endcsname{75.7--77.4}
\expandafter\def\csname num@lad.harm.auc\endcsname{0.86--0.90}
\expandafter\def\csname num@lad.tharm.racc\endcsname{91.9--94.1}
\expandafter\def\csname num@lad.tharm.acc\endcsname{78.6--80.1}
\expandafter\def\csname num@lad.tharm.auc\endcsname{0.90--0.91}
\expandafter\def\csname num@lad.tfharm.racc\endcsname{86.0--91.1}
\expandafter\def\csname num@lad.tfharm.acc\endcsname{70.3--74.0}
\expandafter\def\csname num@lad.tfharm.auc\endcsname{0.80--0.85}
\expandafter\def\csname num@lad.tface.racc\endcsname{99.2--99.3}
\expandafter\def\csname num@lad.tface.acc\endcsname{90.1--92.2}
\expandafter\def\csname num@lad.tface.auc\endcsname{0.99}
\expandafter\def\csname num@lad.tctx.racc\endcsname{98.8--99.1}
\expandafter\def\csname num@lad.tctx.acc\endcsname{89.2--92.2}
\expandafter\def\csname num@lad.tctx.auc\endcsname{0.98--0.99}
\expandafter\def\csname num@lad.gray.racc\endcsname{98.9--99.3}
\expandafter\def\csname num@lad.gray.acc\endcsname{89.9--94.5}
\expandafter\def\csname num@lad.gray.auc\endcsname{0.98--1.00}
\expandafter\def\csname num@lad.orig.racc\endcsname{99.3--99.7}
\expandafter\def\csname num@lad.orig.acc\endcsname{91.9--95.2}
\expandafter\def\csname num@lad.orig.auc\endcsname{0.99--1.00}
\expandafter\def\csname num@lad.tight.racc\endcsname{99.3--99.4}
\expandafter\def\csname num@lad.tight.acc\endcsname{91.3--94.0}
\expandafter\def\csname num@lad.tight.auc\endcsname{0.99--1.00}
\expandafter\def\csname num@lad.gap\endcsname{16--17}
\expandafter\def\csname num@tt.blur1.miss\endcsname{16--24}
\expandafter\def\csname num@tt.blur2.miss\endcsname{17--26}
\expandafter\def\csname num@tt.blur4.miss\endcsname{12--25}
\expandafter\def\csname num@tt.blur8.miss\endcsname{4--18}
\expandafter\def\csname num@tt.orig.miss\endcsname{9--15}
\expandafter\def\csname num@tt.tight.fpr\endcsname{6--12}
\expandafter\def\csname num@tt.blur1.fpr.max\endcsname{1.5}
\expandafter\def\csname num@tt.blur1.fpr.min\endcsname{0.7}
\expandafter\def\csname num@tt.blur1.auc.min\endcsname{0.97}
\expandafter\def\csname num@tt.blur1.auc.max\endcsname{0.99}
\expandafter\def\csname num@tt.blur2.fpr.max\endcsname{4.1}
\expandafter\def\csname num@tt.blur2.fpr.min\endcsname{1.4}
\expandafter\def\csname num@tt.blur2.auc.min\endcsname{0.95}
\expandafter\def\csname num@tt.blur2.auc.max\endcsname{0.99}
\expandafter\def\csname num@tt.blur4.fpr.max\endcsname{16.1}
\expandafter\def\csname num@tt.blur4.fpr.min\endcsname{4.2}
\expandafter\def\csname num@tt.blur4.auc.min\endcsname{0.91}
\expandafter\def\csname num@tt.blur4.auc.max\endcsname{0.96}
\expandafter\def\csname num@tt.blur8.fpr.max\endcsname{45.5}
\expandafter\def\csname num@tt.blur8.fpr.min\endcsname{26.0}
\expandafter\def\csname num@tt.blur8.auc.min\endcsname{0.78}
\expandafter\def\csname num@tt.blur8.auc.max\endcsname{0.91}
\expandafter\def\csname num@tt.low56.fpr.max\endcsname{3.3}
\expandafter\def\csname num@tt.low56.fpr.min\endcsname{0.8}
\expandafter\def\csname num@tt.low56.auc.min\endcsname{0.95}
\expandafter\def\csname num@tt.low56.auc.max\endcsname{0.99}
\expandafter\def\csname num@tt.low28.fpr.max\endcsname{14.3}
\expandafter\def\csname num@tt.low28.fpr.min\endcsname{5.0}
\expandafter\def\csname num@tt.low28.auc.min\endcsname{0.92}
\expandafter\def\csname num@tt.low28.auc.max\endcsname{0.96}
\expandafter\def\csname num@tt.low14.fpr.max\endcsname{62.1}
\expandafter\def\csname num@tt.low14.fpr.min\endcsname{21.3}
\expandafter\def\csname num@tt.low14.auc.min\endcsname{0.80}
\expandafter\def\csname num@tt.low14.auc.max\endcsname{0.88}
\expandafter\def\csname num@tt.jpeg20.fpr.max\endcsname{9.7}
\expandafter\def\csname num@tt.jpeg20.fpr.min\endcsname{8.1}
\expandafter\def\csname num@tt.jpeg20.auc.min\endcsname{0.96}
\expandafter\def\csname num@tt.jpeg20.auc.max\endcsname{0.98}
\expandafter\def\csname num@tt.jpeg5.fpr.max\endcsname{33.3}
\expandafter\def\csname num@tt.jpeg5.fpr.min\endcsname{22.2}
\expandafter\def\csname num@tt.jpeg5.auc.min\endcsname{0.85}
\expandafter\def\csname num@tt.jpeg5.auc.max\endcsname{0.89}
\expandafter\def\csname num@tt.harm.fpr.max\endcsname{53.5}
\expandafter\def\csname num@tt.harm.fpr.min\endcsname{15.2}
\expandafter\def\csname num@tt.harm.auc.min\endcsname{0.63}
\expandafter\def\csname num@tt.harm.auc.max\endcsname{0.77}
\expandafter\def\csname num@tt.tight_harm.fpr.max\endcsname{80.3}
\expandafter\def\csname num@tt.tight_harm.fpr.min\endcsname{31.9}
\expandafter\def\csname num@tt.tight_harm.auc.min\endcsname{0.47}
\expandafter\def\csname num@tt.tight_harm.auc.max\endcsname{0.65}
\expandafter\def\csname num@tt.gray.fpr.max\endcsname{1.8}
\expandafter\def\csname num@tt.gray.fpr.min\endcsname{0.6}
\expandafter\def\csname num@tt.gray.auc.min\endcsname{0.98}
\expandafter\def\csname num@tt.gray.auc.max\endcsname{0.99}
\expandafter\def\csname num@tt.tight_ctx.fpr.max\endcsname{63.1}
\expandafter\def\csname num@tt.tight_ctx.fpr.min\endcsname{10.4}
\expandafter\def\csname num@tt.tight_ctx.auc.min\endcsname{0.68}
\expandafter\def\csname num@tt.tight_ctx.auc.max\endcsname{0.87}
\expandafter\def\csname num@tt.ctx_only.fpr.max\endcsname{25.2}
\expandafter\def\csname num@tt.ctx_only.fpr.min\endcsname{2.7}
\expandafter\def\csname num@tt.ctx_only.auc.min\endcsname{0.87}
\expandafter\def\csname num@tt.ctx_only.auc.max\endcsname{0.93}
\expandafter\def\csname num@tt.orig.fpr.max\endcsname{0.9}
\expandafter\def\csname num@tt.orig.fpr.min\endcsname{0.6}
\expandafter\def\csname num@cc.nid\endcsname{80}
\expandafter\def\csname num@cc.ncell\endcsname{1{,}000}
\expandafter\def\csname num@cc.aa\endcsname{87--89}
\expandafter\def\csname num@cc.at\endcsname{31--33}
\expandafter\def\csname num@cc.ta\endcsname{11--12}
\expandafter\def\csname num@cc.tt\endcsname{3.6}
\expandafter\def\csname num@cc.flip.asd\endcsname{63--64}
\expandafter\def\csname num@cc.flip.int\endcsname{88}
\expandafter\def\csname num@cc.flip.any\endcsname{65--88}
\expandafter\def\csname num@cc.blur.tt\endcsname{3--6}
\expandafter\def\csname num@cc.blur.at\endcsname{49--71}
\expandafter\def\csname num@cc.eta.face\endcsname{37--40}
\expandafter\def\csname num@cc.eta.periph\endcsname{13--16}
\expandafter\def\csname num@cc.eta.deg\endcsname{2--5}
\expandafter\def\csname num@occ.max\endcsname{0.83}
\expandafter\def\csname num@occ.pct\endcsname{9}
\expandafter\def\csname num@occ.n\endcsname{600}
\expandafter\def\csname num@occ.margin\endcsname{9.1}
\expandafter\def\csname num@occ.flip\endcsname{0.3}
\expandafter\def\csname num@fn.np\endcsname{39}
\expandafter\def\csname num@fn.multi\endcsname{31}
\expandafter\def\csname num@fn.cov\endcsname{74.4}
\expandafter\def\csname num@fn.nimg\endcsname{2{,}957}
\expandafter\def\csname num@fn.u\endcsname{971}
\expandafter\def\csname num@fn.u.ncl\endcsname{14}
\expandafter\def\csname num@fn.effp\endcsname{14.1}
\expandafter\def\csname num@fn.pur.frp\endcsname{92.2}
\expandafter\def\csname num@fn.pur.fnp\endcsname{96.5}
\expandafter\def\csname num@fn.arip\endcsname{0.89}
\expandafter\def\csname num@fn.single\endcsname{8}
\expandafter\def\csname num@pv.cprec\endcsname{84.0}
\expandafter\def\csname num@pv.crec\endcsname{96.5}
\expandafter\def\csname num@pv.cfmr\endcsname{1.4}
\expandafter\def\csname num@fn.n\endcsname{41}
\expandafter\def\csname num@fn.eff\endcsname{10.1}
\expandafter\def\csname num@fn.max\endcsname{971}
\expandafter\def\csname num@fn.pur.fr\endcsname{91.4}
\expandafter\def\csname num@fn.pur.fn\endcsname{89.6}
\expandafter\def\csname num@fn.ari\endcsname{0.70}
\expandafter\def\csname num@pv.npairs\endcsname{4.4}
\expandafter\def\csname num@pv.auc\endcsname{0.991}
\expandafter\def\csname num@pv.prec\endcsname{85.4}
\expandafter\def\csname num@pv.rec\endcsname{92.6}
\expandafter\def\csname num@pv.fmr\endcsname{1.2}
\expandafter\def\csname num@kit.n\endcsname{672}
\expandafter\def\csname num@fn.acc.min\endcsname{92.7}
\expandafter\def\csname num@fn.acc.max\endcsname{98.5}
\expandafter\def\csname num@un.eff.union\endcsname{91.1}
\expandafter\def\csname num@un.eff.lo\endcsname{81.0}
\expandafter\def\csname num@un.eff.hi\endcsname{98.9}
\expandafter\def\csname num@un.union.min\endcsname{88.4}
\expandafter\def\csname num@un.union.max\endcsname{96.5}
\expandafter\def\csname num@conf.n\endcsname{20}
\expandafter\def\csname num@conf.img\endcsname{1{,}914}
\expandafter\def\csname num@conf.sens.min\endcsname{75.7}
\expandafter\def\csname num@conf.sens.max\endcsname{93.0}
\expandafter\def\csname num@conf.sens.dino\endcsname{96.0}
\expandafter\def\csname num@p4b.acc.min\endcsname{93.1}
\expandafter\def\csname num@p4b.acc.max\endcsname{98.4}
\expandafter\def\csname num@p4.sens95.min\endcsname{96.2}
\expandafter\def\csname num@p4.sens95.max\endcsname{99.8}
\expandafter\def\csname num@tax.acq.p3\endcsname{78.8}
\expandafter\def\csname num@tax.acq.auc\endcsname{0.937}
\expandafter\def\csname num@tax.beh.p3\endcsname{65.6}
\expandafter\def\csname num@tax.demo.p3\endcsname{67.7}
\expandafter\def\csname num@sh.3d.p0\endcsname{93.9}
\expandafter\def\csname num@sh.3d.p3\endcsname{84.2}
\expandafter\def\csname num@sh.3d.auc\endcsname{0.945}
\expandafter\def\csname num@sh.rl.random\endcsname{91.0}
\expandafter\def\csname num@sh.rl.id\endcsname{53.2}
\expandafter\def\csname num@sh.neg.auc\endcsname{0.97}
\expandafter\def\csname num@sh.neg.utk\endcsname{0.94}
\expandafter\def\csname num@sh.resid.acc\endcsname{63.3}
\expandafter\def\csname num@sh.resid.auc\endcsname{0.71}
\expandafter\def\csname num@sh.resid.neg\endcsname{0.85}
\expandafter\def\csname num@sh.resid.negutk\endcsname{0.86}
\expandafter\def\csname num@sh.2d.p3\endcsname{85.4}
\expandafter\def\csname num@sh.nme.blur4\endcsname{1.7}
\expandafter\def\csname num@sf.p3\endcsname{88.8--90.3}
\expandafter\def\csname num@dino.harm\endcsname{77.2}
\expandafter\def\csname num@bulk.nA\endcsname{1{,}104}
\expandafter\def\csname num@bulk.nB\endcsname{2{,}242}
\expandafter\def\csname num@bulk.auc\endcsname{0.997--0.999}
\expandafter\def\csname num@bulk.bacc\endcsname{98--99}
\expandafter\def\csname num@bulk.lso.min\endcsname{18.1}
\expandafter\def\csname num@bulk.lso.max\endcsname{27.7}
\expandafter\def\csname num@ov.all.min\endcsname{0.980}
\expandafter\def\csname num@ov.all.max\endcsname{0.999}
\expandafter\def\csname num@sc.n\endcsname{41}
\expandafter\def\csname num@sc.nge\endcsname{39}
\expandafter\def\csname num@sc.nge.bulk\endcsname{38}
\expandafter\def\csname num@sc.rho\endcsname{0.95}
\expandafter\def\csname num@sc.rho.utk\endcsname{0.69}
\expandafter\def\csname num@tb.n\endcsname{30}
\expandafter\def\csname num@tb.bulk\endcsname{0.94}
\expandafter\def\csname num@tb.utk\endcsname{0.91}
\expandafter\def\csname num@tb.sex\endcsname{0.69}
\expandafter\def\csname num@tb.age\endcsname{0.60}
\expandafter\def\csname num@bulk.itaA\endcsname{51}
\expandafter\def\csname num@bulk.itaB\endcsname{11}
\expandafter\def\csname num@bulk.nO\endcsname{72}
\expandafter\def\csname num@bulk.photo\endcsname{0.88}
\expandafter\def\csname num@bulk.rev.min\endcsname{2.4}
\expandafter\def\csname num@bulk.rev.max\endcsname{12.9}
\expandafter\def\csname num@dino.r2.sharp\endcsname{0.87}
\expandafter\def\csname num@dino.r2.area\endcsname{0.84}
\expandafter\def\csname num@dino.neg\endcsname{0.999}
\expandafter\def\csname num@dino.rho\endcsname{0.79}
\expandafter\def\csname num@dino.rho.asd\endcsname{0.29}
\expandafter\def\csname num@dino.rho.td\endcsname{0.34}
\expandafter\def\csname num@sm.fold.min\endcsname{6}
\expandafter\def\csname num@sm.fold.max\endcsname{11}
\expandafter\def\csname num@sm2.drop\endcsname{3.0--3.5}
\expandafter\def\csname num@sm1.fpr.min\endcsname{1.6}
\expandafter\def\csname num@sm1.fpr.max\endcsname{2.5}
\expandafter\def\csname num@sm2.fpr.min\endcsname{5.0}
\expandafter\def\csname num@sm2.fpr.max\endcsname{9.5}
\expandafter\def\csname num@aug.blur8.min\endcsname{3.5}
\expandafter\def\csname num@aug.blur8.max\endcsname{4.4}
\expandafter\def\csname num@augnb.blur8.min\endcsname{4.9}
\expandafter\def\csname num@augnb.blur8.max\endcsname{8.8}
\expandafter\def\csname num@aug.drop.min\endcsname{2}
\expandafter\def\csname num@aug.drop.max\endcsname{8}
\expandafter\def\csname num@aug.sm2.min\endcsname{3.7}
\expandafter\def\csname num@aug.sm2.max\endcsname{7.7}
\expandafter\def\csname num@sm1.acc.min\endcsname{92.2}
\expandafter\def\csname num@sm1.acc.max\endcsname{94.8}
\expandafter\def\csname num@sm2.acc.min\endcsname{88.8}
\expandafter\def\csname num@sm2.acc.max\endcsname{91.7}
\expandafter\def\csname num@lad.tfharm.neg\endcsname{0.895}
\expandafter\def\csname num@hg.acc.max\endcsname{90.7}
\expandafter\def\csname num@hg.acc.min\endcsname{76.4}
\expandafter\def\csname num@hg.cos.max\endcsname{0.89}
\expandafter\def\csname num@hg.cos.min\endcsname{0.74}
\expandafter\def\csname num@hg.n\endcsname{12}
\expandafter\def\csname num@hg.self\endcsname{99.8}
\expandafter\def\csname num@hg.blur.lo\endcsname{76.4}
\expandafter\def\csname num@hg.blur.hi\endcsname{80.0}
\expandafter\def\csname num@hg.noblur.lo\endcsname{84.6}
\expandafter\def\csname num@hg.noblur.hi\endcsname{90.7}
\expandafter\def\csname num@hg.cos.lo\endcsname{0.68}
\expandafter\def\csname num@hg.cos.hi\endcsname{0.94}
\expandafter\def\csname num@hg.nme.hi\endcsname{3.9}
\expandafter\def\csname num@bl.at.hard\endcsname{31--33}
\expandafter\def\csname num@bl.aa.hard\endcsname{87--89}
\expandafter\def\csname num@bl.ta.hard\endcsname{11--12}
\expandafter\def\csname num@bl.tt.hard\endcsname{0.4--0.7}
\expandafter\def\csname num@bl.at.colour\endcsname{26--27}
\expandafter\def\csname num@bl.aa.colour\endcsname{92}
\expandafter\def\csname num@bl.ta.colour\endcsname{30--40}
\expandafter\def\csname num@bl.tt.colour\endcsname{1.0--1.4}
\expandafter\def\csname num@bl.at.poisson\endcsname{17--20}
\expandafter\def\csname num@bl.aa.poisson\endcsname{96--98}
\expandafter\def\csname num@bl.ta.poisson\endcsname{70--78}
\expandafter\def\csname num@bl.tt.poisson\endcsname{3.4--3.6}
\expandafter\def\csname num@seam.keep\endcsname{97.3}
\expandafter\def\csname num@seam.n\endcsname{1{,}500}
\expandafter\def\csname num@ro.max.region\endcsname{the eyes}
\expandafter\def\csname num@ro.max.pct\endcsname{25}
\expandafter\def\csname num@ro.max.flip\endcsname{2.8}
\expandafter\def\csname num@ro.face.area\endcsname{48}
\expandafter\def\csname num@ro.bg.area\endcsname{47}
\expandafter\def\csname num@ro.face.flip\endcsname{8.3}
\expandafter\def\csname num@ro.bg.flip\endcsname{10.3}
\expandafter\def\csname num@ro.face.pct\endcsname{52}
\expandafter\def\csname num@ro.bg.pct\endcsname{41}
\expandafter\def\csname num@ro.n\endcsname{600}
\expandafter\def\csname num@age.sex0\endcsname{2.7--11.0}
\expandafter\def\csname num@age.sex1\endcsname{1.8--5.8}
\expandafter\def\csname num@age.rho.min\endcsname{$-0.20$}
\expandafter\def\csname num@age.rho.max\endcsname{$-0.11$}
\expandafter\def\csname num@age.young.min\endcsname{2.4}
\expandafter\def\csname num@age.young.max\endcsname{13.8}
\expandafter\def\csname num@age.old.min\endcsname{1.4}
\expandafter\def\csname num@age.old.max\endcsname{5.6}
\expandafter\def\csname num@age.pmax\endcsname{0.022}
\expandafter\def\csname num@mlp.p0\endcsname{99.6--99.9}
\expandafter\def\csname num@mlp.p3\endcsname{91.3--96.6}
\expandafter\def\csname num@mlp.rl.p0\endcsname{98.3--98.6}
\expandafter\def\csname num@mlp.rl.p3\endcsname{55.0--55.2}
\expandafter\def\csname num@sm.unch\endcsname{17.3}
\expandafter\def\csname num@sm.med.asd\endcsname{30}
\expandafter\def\csname num@sm.med.td\endcsname{144}
\expandafter\def\csname num@age.n46\endcsname{123}
\expandafter\def\csname num@age.n79\endcsname{213}
\expandafter\def\csname num@age.n1013\endcsname{71}
\expandafter\def\csname num@age.ns0\endcsname{182}
\expandafter\def\csname num@age.ns1\endcsname{225}
\expandafter\def\csname num@pv.ratio\endcsname{3}


\newcommand{\rqa}{RQ1}\newcommand{\rqb}{RQ2}\newcommand{\rqc}{RQ3}\newcommand{\rqd}{RQ4}\newcommand{\rqe}{RQ5}

\def\FGPaperID{****} 

\title{\LARGE \bf
What Drives Near-Perfect Accuracy in Autism-Labeled Face Classification? An Interventional Study of Benchmark Confounding
}

\author{\authorblockN{
Yassine Himeur\authorrefmark{1},
Khadija Slimani\authorrefmark{2},
Shadi Atalla\authorrefmark{1},
Hussain Al-Ahmad\authorrefmark{1},
Faycal Bensaali\authorrefmark{3}
}
\authorblockA{\authorrefmark{1}
College of Engineering and Information Technology, University of Dubai, Dubai 14143, UAE\\
\authorrefmark{2}
esieaLab LDR, Higher School of Computer Science, Electronics and Automation (ESIEA), Paris 75005, France\\
\authorrefmark{3}
Department of Electrical Engineering, Qatar University, Doha, Qatar\\
Email: \{yhimeur, satalla, halahmad\}@ud.ac.ae,
khadija.slimani@esiea.fr, f.bensaali@qu.edu.qa}
}

\begin{document}

\maketitle
\thispagestyle{empty}
\pagestyle{empty}

\begin{abstract}
Deep networks are reported to separate autistic from typically developing (TD) children in face photographs with 90--99\% accuracy. We ask what such classifiers learn. We audit FADC, to our knowledge the largest public autism-labeled face set (\N{n.total} images) and the one with the highest reported accuracy (99.81\%), by intervening on the evaluation design and on the classifier's input, and by using negative controls whose correct outcome is known in advance. Face-recognition clustering and the structure of the file names agree that the \N{n.asd} autism-labeled images come from a few dozen videos; ten identity clusters hold \N{id.asd.top10}\% of the class, and under a random split \N{leak.asd}\% of autism-labeled test images have the same child in training. A linear probe on frozen features reproduces the published accuracy (\N{p.random.best}\%) and reaches \N{rl.asd.random}\% on \emph{random} labels assigned per child. Identity-disjoint evaluation removes up to \N{p.drop.max} points, but AUC stays above \N{p.identity.aucmin}, because the classes differ in collection source. JPEG file size alone gives \N{pr.fsize.identity}\%; two TD sub-sources are separated as well as ``autism'' from TD (AUC \N{bulk.auc}); and for \N{sc.nge} of \N{sc.n} representations a same-label source contrast is at least as separable as the classes. Landmark-only face shape predicts the label (AUC \N{sh.3d.auc}) but separates two TD collections at least as well (\N{sh.neg.auc}) and memorizes random per-child labels. We also report what did \emph{not} hold: matching TD images to the sharpness of the other source changes few decisions and matching colour as well changes under a tenth, so the source signature is not mainly a quality difference. Performance on this benchmark cannot be attributed to autism. We provide the protocol as a checklist for face-based health benchmarks.
\end{abstract}

\section{INTRODUCTION}

A sizeable literature claims that convolutional networks and vision transformers can recognize autism spectrum disorder (ASD) from a single photograph of a child's face, with reported accuracies between 90\% and 99\%~\cite{beary2020diagnosis,akter2021improved,cao2023vitasd,alkahtani2023deep,alam2023efficient,rezaee2025deep,alnefaie2025application,jaby2023asdevnet}. Most of this work rests on the web-collected Kaggle ``Autistic Children'' set of about 2{,}900 images. A second set, FADC, the ``Face-based ASD Dataset for Children''~\cite{jaby2023asdevnet,fadcrepo}, is with \N{n.total} images the largest public set of its kind that we are aware of and carries the highest accuracy we found, 99.81\%. In late 2025 the Kaggle set collapsed: a publisher was reported to be retracting 38 publications built on it because the images were scraped without consent and the diagnoses were never verified~\cite{mcmurray2025springer,ding2025retraction}. That critique concerns provenance. It leaves open a question that matters for every face-analysis benchmark assembled the same way: \emph{if the labels cannot be trusted, what did the networks learn to reach 99\%?}

This paper answers that question for FADC. The clinical literature that motivates the task reports subtle, group-level differences in three-dimensional facial morphology measured by stereophotogrammetry in clinically characterized cohorts~\cite{aldridge2011facial,tan2017hypermasculinised}; it does not claim individual diagnosis from uncontrolled 2D photographs. A classifier that reaches 99\% on web images is therefore more likely to be exploiting a shortcut~\cite{geirhos2020shortcut} than morphology. FADC makes the suspicion concrete: by its authors' account, ASD images are frames from social-media videos while TD images come from three unrelated child-face collections~\cite{jaby2023asdevnet}. That the classes differ in source is thus documented. What is not known is how much of the reported performance each consequence of that design explains, and whether anything remains once they are controlled.

We turn the suspicion into measurements. Instead of reporting one more accuracy, we intervene on the evaluation design and on the classifier's input, and we rely on negative controls. The study is organized around five research questions.

\textbf{\rqa\ (identity leakage).} Do the same children appear on both sides of a random split, and how much accuracy does that buy?

\textbf{\rqb\ (non-morphological predictors).} How well is the label predicted by inputs that carry no or negligible fine-grained facial morphology, and how well by face shape alone?

\textbf{\rqc\ (source).} How predictive is the collection source, and does separability of sources that share a label match separability of the two classes?

\textbf{\rqd\ (model reliance).} Which input factors change the decisions of high-accuracy models?

\textbf{\rqe\ (what survives).} After every available control, what performance remains, and can it be attributed to autism?

\textbf{Contributions.} (i) To our knowledge, the first identity audit of an autism-labeled face benchmark, validated against a face-recognition-free proxy (file-name structure) and reported with uncertainty over twelve identity partitions. (ii) A \emph{random-label-per-identity} control that isolates identity memorization. (iii) Probes from file statistics, coarse pixels, acquisition, demographic and behavioural covariates, and landmark-only shape. (iv) Same-label source negative controls at two levels of source resolution, and the observation that class separability tracks source separability across representations. (v) Model-level interventions (generic and source-matched degradation, corruption-robust training, harmonization, blended cue-conflict composites, region occlusion), including negative findings. (vi) A reusable checklist. Everything runs on a CPU with frozen public backbones.

\textbf{Scope.} We make no claim about whether autism has a facial or behavioural phenotype. We show that this benchmark cannot inform that question.

\section{RELATED WORK}

\textbf{Autism classification from face images.} Table~\ref{tab:prior} lists representative results. Studies fine-tune ImageNet backbones such as MobileNet, Xception, EfficientNet or ViT on the Kaggle set or its replicas and evaluate on the split shipped with the data or on a random split~\cite{beary2020diagnosis,akter2021improved,mujeebrahman2022identification,cao2023vitasd,alkahtani2023deep,alam2023efficient}. None of the papers we examined reports near-duplicate detection. Two state that splitting was subject-level or subject-independent~\cite{alam2025robust,rezaee2025deep} without saying how subjects were identified in data that carry no identifiers, and one acknowledges that repeated subjects ``might cause dataset leakage'' without testing it~\cite{alnefaie2025application}. Cross-dataset results hint at fragility: 73.5\% on a mixed test set~\cite{alam2024innovative}, below 50\% on a clinically collected set for models trained on video-derived frames~\cite{alam2025robust}, and 86.7\% false positives on East Asian TD children~\cite{lu2021ethnoracial}. Several early papers have been retracted~\cite{frontiers2023retraction,etri2026retraction,mdpi2026retraction,ding2025retraction}. YTUIA~\cite{alam2024innovative} shares FADC's design: ASD frames from behaviour videos~\cite{rajagopalan2013ssbd}, controls from other footage. The Hugging Rain Man corpus~\cite{ji2024hugging}, organized by subject, studies facial \emph{behaviour} (action units) in autistic children, a question distinct from static morphology.

\textbf{Shortcuts, leakage and dataset bias.} Networks exploit any feature that separates the classes in the training distribution~\cite{geirhos2020shortcut,lapuschkin2019unmasking,torralba2011unbiased}. In medical imaging such features have included hospital tokens~\cite{zech2018variable}, skin markings~\cite{winkler2019association} and data-source signatures in COVID-19 radiographs~\cite{degrave2021ai}; Roberts et al.\ speak of ``Frankenstein datasets'' assembled from other datasets~\cite{roberts2021common}. Leakage is a leading cause of irreproducible results~\cite{kapoor2023leakage,varoquaux2022machine}: record-wise splitting inflates clinical prediction~\cite{saeb2017need}, slice-level splitting inflates MRI and OCT classification and yields high accuracy on randomly labeled data~\cite{yagis2021effect,tampu2022inflation}, and near-duplicates affect CIFAR~\cite{barz2020train}, web-scraped face sets~\cite{schlett2024double} and dermatology sets~\cite{abhishek2025investigating}. Causal accounts explain why such failures are invisible to in-distribution testing~\cite{castro2020causality,pearl2009causality}.

\textbf{Reading traits from faces.} Claims that networks infer sensitive traits from faces have been traced to non-facial cues~\cite{leuner2019replication,wang2018deep,aguerayarcas2017physiognomy,wu2016automated}, and benchmark-centred work argues that datasets deserve the scrutiny usually reserved for models~\cite{gebru2021datasheets,raji2021ai,northcutt2021pervasive,recht2019imagenet,oakdenrayner2020hidden}.

\textbf{Search protocol.} Statements about prior work rest on web, publisher-site, arXiv and Crossref searches up to 9 October 2026. Within that search we found no audit of duplicates, identity overlap or source shortcuts in an autism-labeled face set, and no study other than the originating one reporting results on FADC.

\begin{table}[t]
\caption{Reported performance of face-based autism classifiers (as stated in each paper). ``Dup./ID'': whether duplicate or identity handling is described (n/f: not found in the text available to us).}
\label{tab:prior}
\centering\footnotesize
\begin{tabular}{@{}llcc@{}}
\toprule
Study & Data (images) & Acc.\ (\%) & Dup./ID \\
\midrule
Beary et al.~\cite{beary2020diagnosis} & Kaggle (3{,}014) & 94.6 & no \\
Alam et al.~\cite{alam2023efficient} & Kaggle (3{,}014) & 98.9 & n/f \\
Alnefaie et al.~\cite{alnefaie2025application} & Kaggle (2{,}940) & 98.0 & noted$^{\dagger}$ \\
Rezaee et al.~\cite{rezaee2025deep} & Kaggle (2{,}940) & 96.9 & claimed$^{\ddagger}$ \\
Jaby et al.~\cite{jaby2023asdevnet} & FADC (7{,}921) & 99.8 & no \\
\midrule
\textbf{This audit}, random split & FADC & \N{p.random.min}--\N{p.random.best} & --- \\
\textbf{This audit}, identity-disjoint & FADC & \N{p.identity.min}--\N{p.identity.best} & yes \\
\bottomrule
\end{tabular}\\[2pt]
\parbox{\columnwidth}{\scriptsize $^{\dagger}$Leakage acknowledged as a possibility, not tested. $^{\ddagger}$Subject-level split asserted; identification method not described.}
\end{table}

\section{DATASET AND FRAMING}

\subsection{FADC as distributed}
The public repository~\cite{fadcrepo} contains two folders, ASD (\N{n.asd} images) and TD (\N{n.td} images), with no split, subject identifiers, source list, licence or consent statement. The originating paper states that TD images ``were sourced from 3 datasets'' of children's faces and that ASD images ``were collected from ASD patients' videos from social media'', citing a corpus of 75 parent-uploaded videos~\cite{jaby2023asdevnet,rajagopalan2013ssbd}; it reports a 6{,}337/1{,}584 split without describing how it was drawn. No diagnostic verification is documented. We write ``ASD-labeled'' throughout and treat the label as a property of the collection process, not of the child.

\begin{table}[t]
\caption{Forensic and identity structure of FADC.}
\label{tab:forensics}
\centering\footnotesize
\begin{tabular}{@{}lrr@{}}
\toprule
 & ASD-labeled & TD \\
\midrule
Images & 3{,}976 & 3{,}945 \\
Stored at $224{\times}224$ (\%) & 100.0 & 86.6 \\
JPEG quantization signatures & 1 & 9 \\
Files with EXIF/ICC/comment & 0 & 81 \\
Median file size (kB) & 11.8 & 16.0 \\
Redundant exact duplicates & 1 & 8 \\
In a near-duplicate group (\%) & 58.1 & 4.2 \\
Identity clusters (primary) & 80 & 1{,}843 \\
\quad range, 8 alt.\ partitions & 43--282 & 1{,}328--2{,}449 \\
Parsed file-name prefixes (videos) & 39 & --- \\
Largest cluster (images) & 780 (19.6\%) & 43 (1.1\%) \\
Share of 10 largest clusters (\%) & 73.3 & 7.4 \\
Effective no.\ of identities$^{*}$ & 11.9 & 551 \\
Test images with train match$^{\dagger}$ (\%) & 99.3 & 64.3 \\ 
\bottomrule
\end{tabular}\\[2pt]
\parbox{\columnwidth}{\scriptsize $^{*}$Inverse Simpson index of cluster sizes. $^{\dagger}$Same identity cluster present in the training folds of a random stratified 5-fold split.}
\end{table}

File-level forensics already separate the classes (Table~\ref{tab:forensics}). Every ASD file is a $224{\times}224$ baseline JPEG with the same quantization tables and no metadata; \N{fn.cov}\% of the file names consist of a prefix followed by a frame counter. The TD folder mixes \N{fz.td.nq} JPEG quantization signatures and \N{fz.td.png} PNG files. File names expose TD sub-sources: \N{fz.td.utk} files follow the naming pattern of the UTKFace corpus~\cite{zhang2017age}, which encodes age (here 4--13 years), sex and ethnicity (\emph{chips}); the bulk of the class splits into files with short numeric names (\emph{bulk-A}, \N{bulk.nA}) and long numeric names (\emph{bulk-B}, \N{bulk.nB}); \N{fz.td.web} files differ in size or encoding (\emph{web}); \N{bulk.nO} fit none of these. Bulk-A and bulk-B are encoded identically (same size, tables and file-size distribution) but picture different populations: the median skin-tone angle is \N{bulk.itaA} versus \N{bulk.itaB}. A ``source'' in this paper is thus a collection, with its own children, demographics and photographic habits, not only an encoding pipeline.

\subsection{What can and cannot be identified}
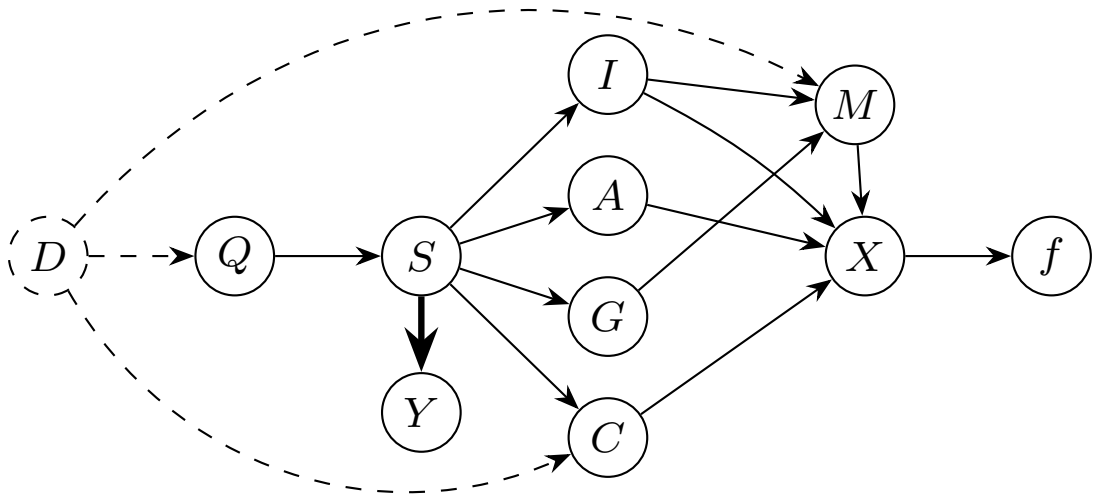
\begin{figure}[t]
\centering
\begin{tikzpicture}[>=Stealth,node distance=5mm and 7mm,every node/.style={font=\footnotesize},
 v/.style={draw,circle,inner sep=1pt,minimum size=5.2mm},h/.style={draw,circle,dashed,inner sep=1pt,minimum size=5.2mm}]
\node[h] (D) {$D$};
\node[v,right=of D] (Q) {$Q$};
\node[v,right=of Q] (S) {$S$};
\node[v,below=of S] (Y) {$Y$};
\node[v,right=of S,yshift=12mm] (I) {$I$};
\node[v,right=of S,yshift=4mm] (A) {$A$};
\node[v,right=of S,yshift=-4mm] (G) {$G$};
\node[v,right=of S,yshift=-12mm] (C) {$C$};
\node[v,right=11mm of A,yshift=6mm] (M) {$M$};
\node[v,right=24mm of S] (X) {$X$};
\node[v,right=of X] (F) {$f$};
\draw[->,dashed] (D)--(Q); \draw[->] (Q)--(S); \draw[->,very thick] (S)--(Y);
\draw[->] (S)--(I); \draw[->] (S)--(A); \draw[->] (S)--(G); \draw[->] (S)--(C);
\draw[->] (I)--(M); \draw[->] (G)--(M); \draw[->] (M)--(X); \draw[->] (A)--(X); \draw[->] (C)--(X); \draw[->] (I) to[bend left=8] (X); \draw[->] (X)--(F);
\draw[->,dashed] (D) to[bend left=38] (M); \draw[->,dashed] (D) to[bend right=42] (C);
\end{tikzpicture}
\caption{Assumed structure. $D$: true diagnosis (unobserved); $Q$: curation; $S$: source; $Y$: folder label; $I$: identity; $A$: acquisition; $G$: demographics; $C$: behaviour and content; $M$: morphology; $X$: image; $f$: classifier. Dashed: unobserved or hypothesized. \rqa\ blocks $I$ by design; \rqb\ probes $A$, $G$, $C$ and a landmark proxy of $M$; \rqc\ varies $S$ with $Y$ fixed; \rqd\ edits $X$.}
\label{fig:dag}
\end{figure}

Fig.~\ref{fig:dag} states the assumed data-generating structure. True diagnostic status $D$ is \emph{unobserved}. A curation step $Q$ decided which media entered which folder; we assume, charitably, that $Q$ depended on $D$ through how videos were tagged online. $Q$ fixes the source $S$, and the folder, hence the label $Y$, is a deterministic function of $S$. The source determines which children are present (identity $I$), how they were recorded (acquisition $A$: resolution, compression, sharpness, framing), who they are demographically ($G$: age, sex, ethnicity) and what they are doing (behaviour and content $C$: pose, expression, scene). The image $X$ is produced from $I$, $A$, $C$ and facial morphology $M$, which depends on $I$, $G$ and, hypothetically, $D$. Behaviour $C$ may also depend on $D$.

We separate two levels of causal question. \emph{Model level.} For a transformation $g$ of the input or of the evaluation design, the quantity $\tau_g=\mathbb{E}[f(g(X))-f(X)]$ is the effect of $g$ on the classifier $f$. It is identified by construction, because we apply $g$ ourselves; it says what $f$ is sensitive to, and nothing about children. All image edits in this paper are interventions in this sense, i.e.\ counterfactual stress tests of $f$. \emph{Data-generating level.} The effects of scientific interest, $D\!\rightarrow\!M\!\rightarrow\!X$ and $D\!\rightarrow\!C\!\rightarrow\!X$, are \emph{not identified} from FADC under any analysis: $D$ is unobserved; $Y$ is a function of $S$ and not a measurement of $D$; and positivity fails~\cite{pearl2009causality}, since no ASD-labeled image was acquired the way TD images were. Our claims are therefore of two kinds only: what $f$ depends on (model level), and that the observed association between $f(X)$ and $Y$ is reproduced by paths that do not pass through $D$ (\rqa--\rqc). We do not claim that $D$ has no effect on $M$ or $C$.

\section{AUDIT PROTOCOL}

\subsection{Classifiers under audit}
We use frozen ImageNet backbones~\cite{deng2009imagenet} exported to ONNX from \texttt{timm}~\cite{wightman2019timm,onnxmodelzoo}: MobileNetV2~\cite{sandler2018mobilenetv2}, EfficientNet-B0~\cite{tan2019efficientnet}, ResNet-18/50~\cite{he2016deep}, ConvNeXt-T~\cite{liu2022convnet}, and a self-supervised DINO ViT-S/16~\cite{caron2021emerging,dosovitskiy2021image}. Images are resized to $224{\times}224$; the standardized penultimate activation feeds an $\ell_2$-regularized logistic regression ($C{=}0.1$, fixed in advance). A linear probe is deliberately the weakest reasonable learner: if it reproduces the published accuracy, fine-tuning is not needed to explain it. A two-layer MLP head gives the same pattern (P3 accuracy \N{mlp.p3}\%; random per-identity labels \N{mlp.rl.p0}\% under P0); we did not fine-tune (Sec.~\ref{sec:discussion}). As an identity-optimized reference we probe ArcFace embeddings~\cite{deng2019arcface}.

\subsection{Identities (\rqa)}
\textbf{Duplicates.} Exact duplicates are found by hashing decoded pixels, near duplicates with a 64-bit DCT perceptual hash~\cite{zauner2010implementation} (Hamming distance $\le 8$, connected components).

\textbf{Face-recognition clusters.} Faces are detected with YuNet~\cite{wu2023yunet} (found in all but \N{det.miss} images), aligned by five landmarks, and embedded with ArcFace (ResNet-50, WebFace600K)~\cite{deng2019arcface,insightface}. Recognition is used \emph{only} to group images; no identity is named or linked to external data. The primary partition is average-linkage clustering cut at cosine similarity 0.40; eight alternatives vary linkage, threshold and recognizer (SFace~\cite{zhong2021sface}).

\textbf{A recognition-free proxy.} Most ASD file names have the form \emph{prefix--0--counter}. A fixed parsing rule (the prefix is the string before the first interior zero; names of three digits or fewer cannot be split) assigns \N{fn.nimg} images (\N{fn.cov}\%) to \N{fn.np} prefixes, which we take as videos; the remaining names are too short to split and are kept as one block. The rule uses no image content, although we derived it by reading the names and a few prefixes are ambiguous. It yields a grouping that does not rely on face recognition, and proxy labels (same prefix or not) for \N{pv.npairs} million pairs among the parsed images.

\textbf{Partitions and uncertainty.} Because there is no ground truth, every identity-dependent result is computed under twelve partitions: the nine recognition partitions; \emph{file-name} (ASD by video, TD by primary cluster); \emph{joint} (connected components of file-name and primary clusters); and \emph{union} (components over all partitions, a deliberately over-merged worst case). Intervals combine a bootstrap over identity clusters~\cite{efron1993introduction} with the choice of partition. The clusters have not been verified by human annotators.

\textbf{Split protocols.} (P0) random stratified 5-fold; (P1) exact duplicates removed; (P2) one image per near-duplicate group; (P3) identity-disjoint stratified group 5-fold; (P4) one image per identity, also in an identity-balanced form with equal numbers of ASD-labeled and TD identities.

\textbf{Random-label control.} Inside the ASD folder we assign each identity cluster a random binary pseudo-label and train the same probes. Under P3 the correct answer is chance; any excess under P0 is identity leakage.

\subsection{Predictors without, and with only, face shape (\rqb)}
Gradient-boosted trees are trained on: (a) \emph{pixel-free} inputs (file size, container metadata); (b) \emph{coarse pixels} ($4{\times}4$ and $8{\times}8$ thumbnails, colour histograms), which retain layout and colour but negligible fine-grained morphology; (c) \N{n.attr} covariates in three groups that play different roles in Fig.~\ref{fig:dag}: \emph{acquisition} $A$ (sharpness, high-frequency energy, blockiness, brightness, contrast, saturation, face-box size and position; 15), a \emph{demographic} proxy for $G$ (skin-tone angle; apparent age and sex could not be estimated reliably: an off-the-shelf estimator had a mean absolute age error of \N{age.mae} years on the age-labelled TD files), and \emph{behaviour/content} $C$ (landmark pose proxies and expression scores from an off-the-shelf recognizer~\cite{opencvzoo} not validated on children; 10). Acquisition covariates cannot be caused by autism; behavioural ones could be, and we use them only to show that they are confounded with source here.

\textbf{Shape only.} As a proxy for $M$ that excludes texture, colour and compression, we estimate 106 2D and 68 3D landmarks~\cite{insightface}, remove translation, scale and rotation by generalized Procrustes analysis (in 3D, which also removes head pose), and classify the normalized coordinates; a rigid subset (nose and eyes) reduces the influence of expression. The complement is \emph{shape-free texture}: the face warped piecewise-affinely to the mean shape. A 3D morphable-model fit was not available to us.

\subsection{Source controls (\rqc)}
(i) \emph{Same-label negative controls}: classify chips versus bulk, and bulk-A versus bulk-B. Both pairs share the label TD, so any separability reflects the collection (its encoding, its photography, or who is pictured), not diagnosis. (ii) \emph{Chance check}: random halves of one source. (iii) \emph{Leave-source-out}: train with one TD source and measure specificity on the others. (iv) \emph{Tracking}: for \N{sc.n} representations (backbones, controlled views, shape, covariates), compare the P3 AUC for ASD versus TD with the AUC of each negative control, and with unrelated tasks (sex, age) as a generic-information baseline. (v) \emph{Measured-covariate overlap}: a cross-fitted propensity $e(x)=P(Y{=}1\,|\,\text{covariates})$, with the deep probes re-evaluated inside regions of common support. This is a sensitivity analysis, not an adjustment: positivity is violated by design.

\subsection{Model-level interventions (\rqd, \rqe)}
\textbf{Generic degradation.} P3 probes trained on originals are tested on held-out images after Gaussian blur, resolution reduction or JPEG re-encoding. \textbf{Source-matched degradation.} Because generic corruption can destabilize any classifier, we also move TD images toward the ASD source: each TD image is reduced in resolution until its Laplacian variance equals that of a randomly drawn ASD-labeled image (SM-1), optionally after matching its Lab colour mean and variance to that image (SM-2). \textbf{Corruption-robust training.} Probes are retrained with all degraded views as augmentation, or with one family held out, and the tests repeated. \textbf{Harmonization.} Probes are retrained and tested on views that equalize colour, resolution and compression; a grid of twelve settings (224/112/56\,px, with and without blur and histogram equalization) checks that conclusions do not hinge on one pipeline, and we measure how much identity and landmark geometry each setting preserves. \textbf{Cue-conflict composites.} In the aligned frame the face interior of one held-out child is combined with the periphery of another, crossing class of interior and periphery, with hard pasting, colour-matched pasting and Poisson blending; a \emph{seam control} hard-pastes two frames of the same child. Images are sampled identity-balanced. \textbf{Occlusion.} A $7{\times}7$ gray grid~\cite{zeiler2014visualizing} and landmark-defined regions (eyes, nose, mouth, cheeks, forehead, whole face, hair and background) filled with gray or with blur in-painting.

Statistics are computed with scikit-learn~\cite{pedregosa2011scikit}.

\section{RESULTS}
\subsection{\rqa: one class is a few dozen videos}

\begin{figure*}[t]
\centering
\includegraphics[width=0.98\textwidth]{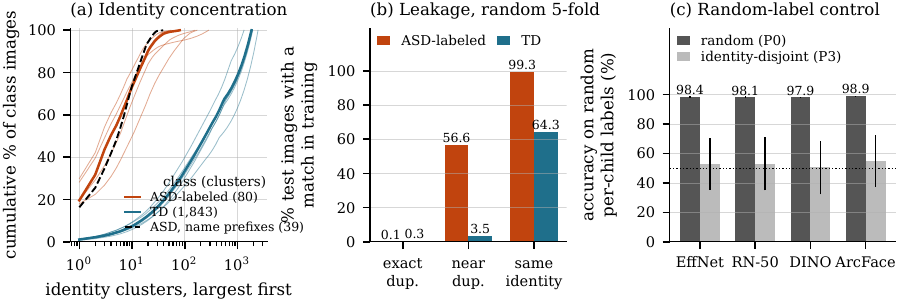}
\caption{Identity structure and leakage. (a) Cumulative share of images held by identity clusters; thin lines are alternative partitions, the dashed line the \N{fn.np} parsed file-name prefixes (share of parsed images). (b) Share of test images with an exact duplicate, a near-duplicate, or the same identity in the training folds of a random split. (c) Accuracy on \emph{random} pseudo-labels assigned per identity inside the ASD folder (mean and s.d.\ over 25 folds; dotted: chance).}
\label{fig:identity}
\end{figure*}

\textbf{Recognition clusters and file names agree.} Face-recognition clustering yields \N{id.asd.n} ASD-labeled clusters under the primary partition (\N{id.asd.lo}--\N{id.asd.hi} across alternatives); the largest holds \N{id.asd.max} images (\N{id.asd.maxpct}\% of the class), ten hold \N{id.asd.top10}\%, and the effective number of identities is \N{id.asd.eff} (Table~\ref{tab:forensics}, Fig.~\ref{fig:identity}a). The file names give \N{fn.np} parsed prefixes (\N{fn.multi} with more than one image; effective number \N{fn.effp}) for \N{fn.cov}\% of the class; the other \N{fn.u} files, with short names, span \N{fn.u.ncl} recognition clusters and are not one video. On the parsed images the two groupings agree closely: \N{fn.pur.frp}\% of images lie in the majority prefix of their recognition cluster and \N{fn.pur.fnp}\% the other way round (adjusted Rand index \N{fn.arip}). A cluster is best read as ``a child in a video''; the class comes from a few dozen videos.

\textbf{Pairwise validation.} With same-prefix membership as proxy truth for \N{pv.npairs} million pairs of parsed ASD-labeled images, ArcFace similarity has AUC \N{pv.auc}. Co-membership in the primary clusters has precision \N{pv.cprec}\% and recall \N{pv.crec}\% against the proxy, with a within-source false-match rate of \N{pv.cfmr}\% (a raw 0.40 threshold: \N{pv.prec}\%, \N{pv.rec}\%, \N{pv.fmr}\%). That is about three orders of magnitude above the cross-class false-match rate ($<10^{-5}$), which confirms that cross-class impostors are too easy to calibrate a threshold. The proxy errs in both directions, so these figures bound, not measure, clustering error. TD clusters have no such proxy and some visibly merge different children, which makes identity-disjoint splits conservative, not leaky. No human verification of the clusters was performed; a blinded same/different annotation of within-source pairs is left to future work.

\textbf{Random splits leak almost every ASD-labeled test image.} Under a random 5-fold split \N{leak.asd}\% of ASD-labeled and \N{leak.td}\% of TD test images have their identity cluster in training (Fig.~\ref{fig:identity}b); across the nine recognition partitions, \N{leak.asd.lo}--\N{leak.asd.hi}\% and \N{leak.td.lo}--\N{leak.td.hi}\%.

\begin{table*}[t]
\caption{Accuracy (\%) of linear probes on frozen features. P0: random split; P2: near-duplicate-free; P3: identity-disjoint under the primary partition and under the file-name partition (FN: ASD by parsed prefix, unparsed files as one block). ``Pooled 95\%'': interval over twelve identity partitions $\times$ identity-cluster bootstrap. P4-bal: one image per identity, equal numbers of ASD-labeled and TD identities.}
\label{tab:protocols}
\centering\footnotesize
\begin{tabular}{@{}lcccccccccc@{}}
\toprule
 & P0 & P2 & \multicolumn{7}{c}{P3 (identity-disjoint)} & P4-bal \\
\cmidrule(lr){4-10}
Backbone & Acc. & Acc. & Acc. & Acc.\ (FN) & Pooled median & Pooled 95\% & Sens. & Spec. & AUC & Acc. \\
\midrule
MobileNetV2 & 99.3 & 99.2 & 91.8 & 93.7 & 92.6 & [76.3, 98.1] & 84.4 & 99.1 & 0.990 & 93.1 \\
EfficientNet-B0 & 99.7 & 99.6 & 95.2 & 94.4 & 95.4 & [81.0, 98.9] & 91.0 & 99.4 & 0.997 & 94.6 \\
ResNet-18 & 98.9 & 98.8 & 93.5 & 93.4 & 94.0 & [84.6, 98.0] & 88.4 & 98.7 & 0.994 & 95.1 \\
ResNet-50 & 99.5 & 99.4 & 93.1 & 92.7 & 93.7 & [79.0, 98.2] & 87.1 & 99.1 & 0.996 & 94.6 \\
ConvNeXt-T & 99.8 & 99.8 & 97.9 & 97.8 & 98.2 & [92.1, 99.5] & 96.1 & 99.7 & 0.999 & 98.4 \\
DINO ViT-S/16 & 99.9 & 99.8 & 98.6 & 98.5 & 98.7 & [92.7, 99.7] & 97.5 & 99.7 & 1.000 & 98.4 \\
\midrule
ArcFace (identity) & 99.1 & 99.0 & 84.6 & 83.8 & 86.2 & [61.5, 95.3] & 70.5 & 98.8 & 0.976 & 85.4 \\ 
\bottomrule
\end{tabular}
\end{table*}

\textbf{A linear probe reproduces the reported accuracy; hashing-based de-duplication changes nothing; identity separation does.} Frozen features with a linear classifier reach \N{p.random.min}--\N{p.random.best}\% under P0 (Table~\ref{tab:protocols}), matching the 99.81\% reported by the dataset's authors~\cite{jaby2023asdevnet}. Removing exact or near duplicates moves accuracy by at most \N{p.nd.maxdiff} points. Holding out identities lowers accuracy by \N{p.drop.min}--\N{p.drop.max} points (error rate $\times$\N{p.err.ratio.min}--\N{p.err.ratio.max}); the loss is in sensitivity (\N{p.identity.sensmin}--\N{p.identity.sensmax}\%) while specificity is unchanged. The file-name partition gives the same picture (\N{fn.acc.min}--\N{fn.acc.max}\%), so the result does not depend on face recognition.

\textbf{Uncertainty over what counts as an identity.} Coarser partitions give lower accuracy (EfficientNet-B0: \N{pt.coarse.acc}\% with \N{pt.coarse.n} ASD clusters, \N{pt.prim.acc}\% with \N{pt.prim.n}, \N{pt.fine.acc}\% with \N{pt.fine.n}; \N{un.eff.union}\% under the over-merged union), the signature of residual leakage when a child is split over clusters. Pooling the twelve partitions with the cluster bootstrap gives the intervals in Table~\ref{tab:protocols}, e.g.\ \N{un.eff.lo}--\N{un.eff.hi}\% for EfficientNet-B0; they are far wider than the fold-to-fold spread suggests. On the \N{conf.n} clusters (\N{conf.img} images) for which recognition and file names agree, held-out sensitivity is \N{conf.sens.min}--\N{conf.sens.max}\% for the five CNNs. The primary P3 figures are best read as upper bounds.

\textbf{Random labels are learned just as well.} With a random pseudo-label per identity inside the ASD folder, all four representations tested reach \N{rl.asd.random}--\N{rl.asd.random.max}\% under a random split and \N{rl.asd.id.min}--\N{rl.asd.id.max}\% under identity-disjoint splits (Fig.~\ref{fig:identity}c). A random split of this folder certifies a classifier for \emph{any} labeling that is constant within a child.

\textbf{Identity is not the main story.} P3 AUC remains $\ge$\N{p.identity.aucmin} for all ImageNet backbones. With one image per identity and equal numbers of ASD-labeled and TD identities (P4-bal), accuracy is still \N{p4b.acc.min}--\N{p4b.acc.max}\%; in the unbalanced P4 the AUC is \N{p.id1.aucmin}--\N{p.id1.aucmax} and sensitivity at 95\% specificity \N{p4.sens95.min}--\N{p4.sens95.max}\%. New children are classified well. The remaining questions ask why.

\subsection{\rqb: file statistics, covariates and face shape}

\begin{table}[t]
\caption{Predictors that use no deep image feature. Accuracy (\%) under P0 and P3, P3 AUC, and the AUC of the same predictor on a same-label negative control (TD bulk-A vs.\ bulk-B). Shape rows use logistic regression, others boosted trees.}
\label{tab:probes}
\centering\footnotesize
\begin{tabular}{@{}lrcccc@{}}
\toprule
 & & \multicolumn{3}{c}{ASD vs.\ TD} & Neg.\,ctl \\
\cmidrule(lr){3-5}
Input & Dim. & P0 & P3 & AUC & AUC \\
\midrule
\multicolumn{6}{@{}l}{\emph{Pixel-free}}\\
JPEG file size & 1 & 85.2 & 84.5 & 0.900 & 0.552 \\
File size + container metadata & 19 & 85.4 & 84.7 & 0.905 & -- \\
\multicolumn{6}{@{}l}{\emph{Coarse pixels}}\\
$4{\times}4$ thumbnail & 48 & 97.0 & 70.2 & 0.904 & -- \\
$8{\times}8$ thumbnail & 192 & 98.0 & 70.1 & 0.928 & 0.980 \\
Colour histogram & 48 & 97.2 & 69.4 & 0.905 & 0.947 \\
\multicolumn{6}{@{}l}{\emph{Covariates}}\\
Acquisition & 15 & 96.0 & 78.8 & 0.937 & 0.982 \\
Demographic proxy (skin tone) & 1 & 70.8 & 67.7 & 0.757 & -- \\
Behaviour/content & 10 & 80.9 & 65.6 & 0.739 & 0.774 \\
All covariates & 26 & 97.7 & 81.3 & 0.963 & 0.989 \\
\multicolumn{6}{@{}l}{\emph{Face shape only (landmarks, Procrustes)}}\\
2D, 106 points & 212 & 91.7 & 85.4 & 0.925 & 0.904 \\
3D, 68 points, pose removed & 204 & 93.9 & 84.2 & 0.945 & 0.966 \\
3D rigid subset (nose, eyes) & 63 & 89.2 & 81.3 & 0.901 & 0.942 \\
3D, covariates regressed out & 204 & -- & 63.3 & 0.708 & 0.850 \\ 
\bottomrule
\end{tabular}
\end{table}

\textbf{Pixel-free and coarse-pixel inputs.} File size alone gives \N{pr.fsize.identity}\% under P3 (Table~\ref{tab:probes}); it is a property of the source, and it barely changes between P0 and P3. An $8{\times}8$ thumbnail gives \N{pr.th8.random}\% under P0 and \N{pr.th8.identity}\% under P3: 192 numbers recognize \emph{which video} a frame comes from.

\textbf{Covariates, by role.} Acquisition covariates, which autism cannot cause, reach \N{tax.acq.p3}\% (AUC \N{tax.acq.auc}) under P3. TD images are \N{u.sharp.ratio} times sharper on average and framed more tightly (face box \N{u.area.td} versus \N{u.area.asd} of the image). Behaviour/content covariates reach \N{tax.beh.p3}\%; TD images are scored ``happy'' with probability \N{u.happy.td} versus \N{u.happy.asd}. This could in principle reflect autism-related behaviour; in FADC it cannot be interpreted, because one class is posed portraits and the other candid video.

\textbf{Shape only.} Procrustes-normalized 3D landmarks, with head pose removed, give \N{sh.3d.p0}\% under P0 and \N{sh.3d.p3}\% under P3 (AUC \N{sh.3d.auc}). Face shape therefore does predict the label, but two controls show that this is not specific to the label. Shape reaches \N{sh.rl.random}\% on random per-identity labels under a random split (\N{sh.rl.id}\% under P3): it encodes who the child is. And shape separates two TD collections at least as well as it separates the classes (negative-control AUC \N{sh.neg.auc}). Those collections differ demographically, so this is the expected behaviour of a representation that carries real, demographic morphology; it shows that a shape signal of this size arises between groups of children who share a label, not that the signal is non-morphological. As a covariate adjustment, regressing pose, expression, face-box size and sharpness out of the coordinates lowers P3 accuracy to \N{sh.resid.acc}\% (AUC \N{sh.resid.auc}); the same residualized coordinates still separate the TD collections at AUC \N{sh.resid.neg}. Because the covariates themselves predict the class, this adjustment can also remove genuine signal and is an upper bound on what they explain. The complement, shape-free texture, retains \N{sf.p3}\% under P3. Age is uncontrolled.

\subsection{\rqc: source separability matches class separability}

\begin{table}[t]
\caption{Source controls under P3. Neg.\ control: AUC for two same-label TD contrasts. Chance: random halves of one source. Unseen-source FPR: share of TD children from bulk-A called ASD when TD is represented in training by bulk-B only (the reverse direction is given in the text). Overlap: ASD-vs-TD AUC inside $0.2\le e(x)\le 0.8$.}
\label{tab:source}
\centering\footnotesize
\begin{tabular}{@{}lccccc@{}}
\toprule
 & \multicolumn{2}{c}{Neg.\ control AUC} & Chance & Unseen & Overlap \\
\cmidrule(lr){2-3}
Backbone & chips/bulk & bulk A/B & AUC & FPR (\%) & AUC \\
\midrule
EfficientNet-B0 & 0.987 & 0.997 & 0.502 & 27.7 & 0.990 \\
ResNet-50 & 0.987 & 0.997 & 0.494 & 26.9 & 0.980 \\
DINO ViT-S/16 & 0.992 & 0.999 & 0.503 & 18.1 & 0.997 \\ 
\bottomrule
\end{tabular}
\end{table}

\begin{figure*}[t]
\centering
\includegraphics[width=0.98\textwidth]{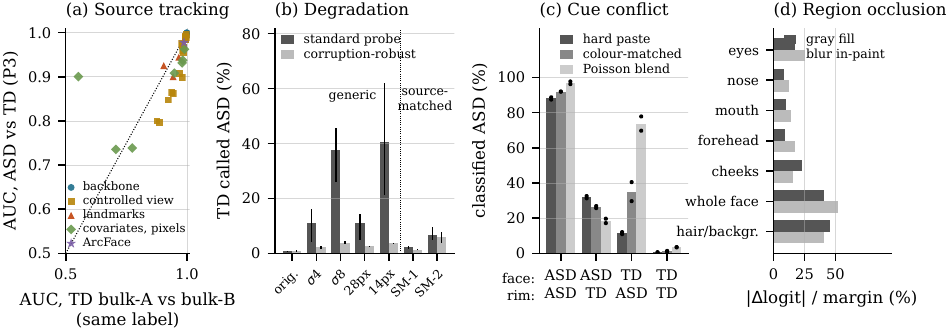}
\caption{(a) For \N{sc.n} representations, the P3 AUC for ASD versus TD against the AUC of a same-label contrast (TD bulk-A vs.\ bulk-B); dotted: equality. (b) False-positive rate on held-out TD images under generic and source-matched degradation, for standard and corruption-robust probes (mean of three backbones; bars: range). (c) Share of cue-conflict composites classified ASD by class of face interior and periphery, for three compositing methods (dots: individual backbones). (d) Mean $|\Delta\text{logit}|$ relative to the decision margin when a landmark-defined region is replaced by gray or by blur in-painting.}
\label{fig:interv}
\end{figure*}

That the classes come from different sources is documented; the empirical question is how far source alone goes. \textbf{As far as the benchmark.} Asked to separate TD bulk-A from bulk-B, two collections with the same label, the probes reach AUC \N{bulk.auc} (balanced accuracy \N{bulk.bacc}\%), the same as their ASD-versus-TD AUC; chips versus bulk gives \N{src.utk.auc}; random halves of one source are at chance (Table~\ref{tab:source}). Bulk-A and bulk-B do not differ in encoding; they differ in who is pictured and how (skin tone and photometry alone separate them at AUC \N{bulk.photo}). A near-perfect score is thus what two unrelated collections of children's faces produce, with no diagnostic difference between them. \textbf{Unseen TD sources are called autistic.} When TD is represented in training by bulk-B only, \N{bulk.lso.min}--\N{bulk.lso.max}\% of bulk-A children are classified ASD (\N{bulk.rev.min}--\N{bulk.rev.max}\% in the reverse direction).

\textbf{Class separability is matched by same-label separability.} Fig.~\ref{fig:interv}a plots, for \N{sc.n} representations, the ASD-versus-TD AUC against the bulk-A/B AUC. For \N{sc.nge} of them a same-label contrast (bulk A/B or chips/bulk) is at least as separable as the classes (within 0.005 AUC); the exceptions are 2D landmarks and expression scores. The two AUCs also rise and fall together (Spearman $\rho{=}$\N{sc.rho} over all \N{sc.n}; \N{tb.bulk} over the \N{tb.n} deep representations), but the representations are not independent and part of this is generic: any view that discards information lowers every AUC, and over the same \N{tb.n} representations the ASD AUC also correlates with the AUC of predicting sex (\N{tb.sex}) or age (\N{tb.age}) on the chips. We therefore rest the argument on the levels, not on the correlation. The same holds for DINO, whose near-perfect P3 score might otherwise suggest a surviving phenotype: its features decode image sharpness (\(R^2{=}\)\N{dino.r2.sharp}) and face-box size (\N{dino.r2.area}) on held-out identities, its bulk-A/B AUC is \N{dino.neg}, and on harmonized images its P3 accuracy drops to \N{dino.harm}\%, like the CNNs.

\textbf{Measured covariates do not span the difference.} A cross-fitted propensity on the \N{n.attr} covariates has AUC \N{ov.prop.auc}; only \N{ov.pct}\% of images fall in $0.2\le e(x)\le 0.8$. Inside that region the deep probes still reach AUC \N{ov.auc.min}--\N{ov.auc.max}, and the result is stable for cut-offs from 0.05--0.95 to 0.4--0.6 (AUC \N{ov.all.min}--\N{ov.all.max}). The difference between the sources is not captured by the covariates we measured.

\subsection{\rqd: what the decisions depend on}

\textbf{Generic degradation changes decisions; source-matched degradation mostly does not.} Standard P3 probes call \N{tt.orig.fpr.min}--\N{tt.orig.fpr.max}\% of held-out TD children ASD. Gaussian blur raises this to \N{tt.blur4.fpr.min}--\N{tt.blur4.fpr.max}\% at $\sigma{=}4$ and \N{tt.blur8.fpr.min}--\N{tt.blur8.fpr.max}\% at $\sigma{=}8$; 14\,px resolution gives \N{tt.low14.fpr.min}--\N{tt.low14.fpr.max}\% (Fig.~\ref{fig:interv}b). These are strong, out-of-distribution corruptions, and two further tests show they should not be read as ``blur looks autistic''. First, when TD images are degraded only until their sharpness matches the ASD source (SM-1), the false-positive rate is \N{sm1.fpr.min}--\N{sm1.fpr.max}\%. Matching colour statistics as well (SM-2) gives \N{sm2.fpr.min}--\N{sm2.fpr.max}\%, a \N{sm.fold.min}- to \N{sm.fold.max}-fold increase over the baseline but still a small minority. Retraining with source-matched TD images leaves P3 accuracy at \N{sm1.acc.min}--\N{sm1.acc.max}\% (SM-1) and \N{sm2.acc.min}--\N{sm2.acc.max}\% (SM-2, \N{sm2.drop} points below originals); retrained probes could also exploit the matching pipeline's own traces, so this is weaker evidence than the test-time result. Second, corruption-robust probes are almost immune to generic degradation (\N{aug.blur8.min}--\N{aug.blur8.max}\% at $\sigma{=}8$; \N{augnb.blur8.min}--\N{augnb.blur8.max}\% when blur is withheld from augmentation). Sharpness is therefore not the cue, and global colour is at most a minor one, although both differ strongly between sources. What robust training does cost is recognition of unseen ASD-labeled children: P3 accuracy falls by \N{aug.drop.min}--\N{aug.drop.max} points, all in sensitivity.

\textbf{Harmonization.} Probes retrained on views that equalize colour, resolution and compression lose much of their margin: P3 accuracy \N{lad.harm.acc}\% on harmonized images and \N{lad.tfharm.acc}\% (AUC \N{lad.tfharm.auc}) on the harmonized aligned face interior, against \N{lad.orig.acc}\% on originals. Harmonization also removes facial detail, so the drop cannot be credited to shortcut removal alone. Over the twelve-setting grid, P3 accuracy is \N{hg.noblur.lo}--\N{hg.noblur.hi}\% for the six settings without blur and \N{hg.blur.lo}--\N{hg.blur.hi}\% for the six with blur, at every resolution. Identity information survives all settings (every image still matches its original by ArcFace in at least \N{hg.self}\% of cases; mean similarity \N{hg.cos.lo}--\N{hg.cos.hi}; landmark displacement at most \N{hg.nme.hi}\% of face size), so the loss is not explained by faces becoming unrecognizable. Once the source cue is weakened, identity leakage becomes the dominant inflation: on the harmonized interior a random split still reports \N{lad.tfharm.racc}\%, \N{lad.gap} points above P3.

\textbf{Cue conflict.} For composites of two held-out children, \N{cc.aa}\% are classified ASD when interior and periphery both come from ASD-labeled images and at most \N{cc.tt}\% when both come from TD images, for any compositing method (Fig.~\ref{fig:interv}c). With hard pasting, replacing only the periphery (outer face, hair, rim) with that of a TD image leaves \N{cc.at}\% classified ASD; replacing only the interior leaves \N{cc.ta}\%. The interior weighs more, but changing only the surroundings removes about \N{cc.flip.asd}\% of ASD decisions. With colour-matched pasting and Poisson blending the ASD-interior/TD-periphery rate is \N{bl.at.colour}\% and \N{bl.at.poisson}\%. The opposite cell depends strongly on the method: a TD interior in an ASD periphery is called ASD in \N{bl.ta.hard}\% of hard-pasted, \N{bl.ta.colour}\% of colour-matched and \N{bl.ta.poisson}\% of Poisson-blended composites. Blending carries the periphery's colour and illumination into the interior while keeping the interior's structure, and the decision follows. In the seam control (two frames of the same child, hard paste), \N{seam.keep}\% of composites keep the decision of the unedited periphery frame, so the seam alone does not drive the effect.

\textbf{No localized region dominates under our tests.} Occluding one $32{\times}32$ cell changes the logit by at most \N{occ.pct}\% of the mean decision margin. With landmark-defined regions and blur in-painting, the largest effect of a single facial part is \N{ro.max.pct}\% of the margin (\N{ro.max.region}; \N{ro.max.flip}\% of decisions flipped). Hiding the whole face (\N{ro.face.area}\% of the image) changes the logit by \N{ro.face.pct}\% of the margin and hiding hair and background (\N{ro.bg.area}\%) by \N{ro.bg.pct}\%, flipping \N{ro.face.flip}\% and \N{ro.bg.flip}\% of decisions (Fig.~\ref{fig:interv}d). Face and surroundings carry comparable weight; this does not exclude distributed facial evidence.

\subsection{\rqe: what survives, and what it means}

After identity-disjoint evaluation, alignment, and harmonization of colour, resolution and compression, \N{lad.tfharm.acc}\% remains. We cannot interpret this residual as ASD-related, for five reasons. (1) It is no larger than what \N{n.attr} covariates achieve without any deep feature (\N{pr.all.identity}\%, AUC \N{pr.all.auc}). (2) The same harmonized representation still separates two TD sources (negative-control AUC \N{lad.tfharm.neg}). (3) \emph{Demographics are uncontrolled.} On the \N{fz.td.utk} TD chips with known age, held out from training, the ASD score decreases weakly with age (Spearman $\rho$ from \N{age.rho.min} to \N{age.rho.max}); children aged 4--6 ($n{=}$\N{age.n46}) are called ASD in \N{age.young.min}--\N{age.young.max}\% of cases against \N{age.old.min}--\N{age.old.max}\% at 10--13 ($n{=}$\N{age.n1013}). The groups are small and cover one TD collection only. On visual inspection several large ASD-labeled clusters show infants and toddlers, younger than any chip, so age could carry part of the residual; no ASD-labeled image has a known age, sex or ethnicity. (4) Behaviour (expression, pose) differs between posed portraits and candid video and may or may not relate to autism; FADC cannot tell. (5) The labels are unverified and the estimate rests on a few dozen videos. No residual signal can be uniquely attributed to autism under the available controls.

\section{DISCUSSION}\label{sec:discussion}

\textbf{What the 99\% measures.} A random split of FADC measures, first, recognition of the collection source. This signal survives every split protocol; is present in file size, acquisition covariates, thumbnails, texture and landmark shape; is matched (within 0.005 AUC) or exceeded by a same-label source contrast for \N{sc.nge} of the \N{sc.n} representations we tested; and is reduced together with those contrasts by harmonization. Second, it measures recognition of previously seen children and scenes, which accounts for the last points of accuracy and for the false sense of precision. Identity-disjoint evaluation is therefore necessary but far from sufficient: on a one-source-per-class dataset it turns an inflated number into a slightly less inflated one.

\textbf{What we did not find.} We expected sharpness to be the shortcut and it is not: matching TD images to the sharpness of the ASD source changes few decisions, matching colour as well changes under a tenth, and corruption-robust probes still separate the classes. The source signature is distributed, which is why no single ``fix'' (de-duplication, blur augmentation, face cropping) restores validity.

\textbf{Implications.} FADC shares its recipe (one class from behaviour videos, the other from unrelated stills or footage) with other autism face sets~\cite{alam2024innovative}, and the Kaggle family shares the absence of identities, provenance and verified labels~\cite{mcmurray2025springer}. We did not re-audit those sets, could not obtain another ethically usable benchmark, and do not claim our numbers transfer. We do suggest that results on such sets be considered uninterpretable until the controls in Table~\ref{tab:checklist} are reported, and that ``subject-level splitting'' asserted without an identity-resolution procedure~\cite{rezaee2025deep,alam2025robust} is not a control.

\begin{table}[t]
\caption{Audit checklist for face-based health benchmarks.}
\label{tab:checklist}
\centering\footnotesize
\begin{tabular}{@{}lp{0.86\columnwidth}@{}}
\toprule
C1 & \textbf{Provenance.} Is every class drawn from more than one source, and every source present in more than one class? If not, the label is not identifiable apart from the source; say so. \\
C2 & \textbf{Identity.} Resolve identities by at least two independent means; report clusters, effective number, leakage rate; evaluate identity-disjoint with intervals over clusters \emph{and} partitions. \\
C3 & \textbf{Random-label control.} Random labels per identity must return chance. \\
C4 & \textbf{Non-image and shape-only predictors.} Report accuracy from file statistics, coarse pixels, acquisition covariates and landmark shape. \\
C5 & \textbf{Same-label negative controls.} Separate sources within one label; leave one source out; check whether class separability tracks source separability. \\
C6 & \textbf{Model-level interventions.} Source-matched degradation, robust training, harmonization, cue conflict; report negative findings. \\
C7 & \textbf{Residual.} Report what survives C2--C6 with demographics stated; make no clinical claim without verified labels and consent. \\
\bottomrule
\end{tabular}
\end{table}

\textbf{Limitations.} (i) \emph{No fine-tuning}: we audit linear and MLP probes on frozen backbones; fine-tuned networks have access to every cue shown here, but our model-level conclusions are established for probes only. (ii) \emph{No identity ground truth}: file names validate recognition clusters for three quarters of the ASD folder and only as a proxy, by a rule we derived from the names; TD counts are rough; the clusters were not verified by human annotators. (iii) \emph{One dataset}, no external validation. (iv) \emph{Demographics uncontrolled}: age, sex and ethnicity affect facial morphology and are confounded with source; TD sub-sources differ demographically, so same-label contrasts mix photographic and population differences. (v) The expression recognizer is not validated on children. (vi) \emph{Interventions are synthetic}: source-matched degradation matches two statistics in one direction, not the video pipeline; harmonization removes facial detail; composites and occlusions are out of distribution. (vii) Sparse landmarks are a coarse, quality-sensitive proxy for morphology. (viii) Without verified diagnoses no experiment on these images can show the absence of an autism-related signal: we show non-identifiability, not absence.

\section{CONCLUSION}

An interventional analysis of a large public autism-labeled facial image benchmark examined evaluation protocols, classifier inputs, and potential confounding factors. Findings revealed pervasive identity overlap and source confounding. Under random splitting, almost every ASD-labeled test image shared an identity with training data. File size predicted class labels, while two typically developing collections were as separable as the autism-labeled and comparison groups using both deep features and facial landmarks. These results demonstrate that high benchmark accuracy does not establish autism-related discrimination. Future studies should verify diagnostic labels, document data provenance, enforce identity-disjoint evaluation, and include source-matched comparisons and negative controls. The protocol provides a reproducible framework for assessing whether facial health benchmarks support their intended claims rather than dataset-specific predictive shortcuts.

\section*{ETHICS STATEMENT}

This study analyses an existing public dataset of children's faces that, as far as its documentation shows, was assembled from online sources without documented guardian consent, ethical review or diagnostic verification~\cite{jaby2023asdevnet,fadcrepo}. We consider this collection practice incompatible with the FG guidelines on potential harms to human subjects and report it under those guidelines rather than claim adherence. Our justification for using the data is that it is public and already used to support diagnostic claims about children; an audit is the only way to test those claims, and its expected effect is to reduce such use. Mitigations: no dataset image is reproduced in the paper. Face recognition and landmarks were used solely to group images and compute aggregate statistics; no child was named, searched for, or linked to any external source. Grouping photographs of minors by inferred identity creates derived biometric information, so we will \emph{not} release embeddings, landmarks or file-to-cluster mappings; we release code and aggregate statistics, and will share mappings only with researchers who hold the dataset and an ethics determination of their own. 

{\small
\bibliographystyle{ieee}
\bibliography{refs}
}

\end{document}